\documentclass[11pt]{article}
\usepackage{paperstyle}
\newtheorem{proposition}{Proposition}
\newcommand{\R}{\mathbb R}
\newcommand{\diag}{\operatorname{diag}}
\newcommand{\ind}{\mathbf 1}

\title{How to Reuse a Representation}
\author{Bingjun Guo}
\date{}

\begin{document}
\maketitle

\begin{abstract}
We study how a learner can reuse a representation across levels of
abstraction. A learner might, for instance, use a summary of its training
history to make predictions. But what suffices for prediction may no
longer suffice when the learner wants to learn from a new example.
Two histories can give the same scores on every query and lead to
opposite decisions after the same new example.

To reuse the summary for further learning, the learner needs a way to
update it directly. The result should be the same as if it had added
the new example to the history and computed the summary again. More
generally, we study when an operation at one level of abstraction
induces a well-defined operation at another.

For regularized least squares with updates in a fixed subspace,
arbitrary real targets and unrestricted queries, scores before and
after all possible single updates determine the coarsest partition
of histories that preserves every score after every finite sequence
of allowed updates.
We then fix a simpler state and construct operations on it. A sequence
can induce such an operation even when its individual steps cannot.
For the normalized eigenvalue gap of a positive definite matrix in
dimension at least two, a fixed batch of rank-one updates scaled by
the initial trace acts on the gap alone for all such matrices exactly
when the total increment is isotropic. In a study of neural features,
we show when the order of detector scores suffices for selection and
calibration. A change of units can reverse that order while preserving
every logit of the original classifier.

We present the ideas through concrete examples and reserve a fuller
formulation in the language of category theory for a separate treatment.
\end{abstract}

\section{Reusing a representation across levels of abstraction}

Consider a simple problem in continual learning. A learner has kept
a summary $q(x)$ of its training history $x$ but no longer has the
history itself. Now a new example arrives. Write $a$ for the operation
of appending it to the history. To update the summary directly, the
learner needs a rule $\bar a$ such that
\[
                 q(a(x))=\bar a(q(x))\qquad\text{for all allowed }x.
\]
Such a rule exists exactly when adding the same example to two
histories with identical summaries always gives identical new summaries.
More generally, $a$ acts on a concrete state $x$ and $\bar a$ acts
on its description $q(x)$. If every allowed operation induces such a
rule, the learner can use the result of one operation to choose the next
and continue at the level of descriptions.

\paragraph{Constructing a state.}
Fix the operations and group histories that agree on every observation
the learner can make by continuing from them. In general this involves
looking arbitrarily far ahead. In our least-squares setting it suffices
to know the scores now and how they would change in response to each
possible next example. Section~\ref{sec:updates} shows how to learn
these responses along one sequence of chosen examples and update the
responses themselves. A richer state can answer new queries while
preserving the earlier task's update rule, even as the predictions change.

\paragraph{Constructing an operation.}
Now fix the description $q$. Two situations may call for different
actions to achieve the same result. A controller that learns to
distinguish them and compensate can let a planner use the same
instruction in both. It can also combine steps whose individual
effects $q(x)$ fails to predict.
In Section~\ref{sec:gap} the planner specifies how much to reduce a
measure of curvature variation. We derive the choices the controller
can make while delivering that effect.

The two constructions meet when a learner reuses a classifier's
features to detect unfamiliar inputs. We first derive which comparisons
between images the detector must preserve. We then show how to
compensate for a change of units before making those comparisons
(Sections~\ref{sec:coordinates} and~\ref{sec:refit}).

These constructions take either the operations or the representation
as given. How a learner comes to discover both through experience
and uses them to form further levels remains open.

\clearpage
\section{Deriving a state from what the learner can do}
\label{sec:contexts}

Let $\mathcal C_i$ contain all permitted ways to continue from a state
$s\in X_i$ to an observation, such as reading a score now or after an update.
Each continuation fixes its inputs and random choices. Failure is observable
at each step and absorbing. Grouping states that agree under all these
continuations gives \emph{contextual equivalence} \citep{pitts2002operational}.
\begin{equation}
 s\sim_i u \quad\Longleftrightarrow\quad
 c(s)=c(u)\quad\text{for every }c\in\mathcal C_i.
 \label{eq:contexts}
\end{equation}

\begin{proposition}[A state for the allowed operations]\label{prop:quotient}
Write $q_i(s)=[s]$ for the group containing $s$. This is the coarsest
partition that retains every observation in $\mathcal C_i$. Suppose that
whenever $a\colon X_i\to X_j$ is allowed and $c\in\mathcal C_j$, the
continuation $c\circ a$ belongs to $\mathcal C_i$. Each operation then
induces a unique operation $\bar a$ on the groups, and
\begin{equation}
 q_j\circ a=\bar a\circ q_i,\qquad
 \overline{b\circ a}=\bar b\circ\bar a
 \label{eq:quotient}
\end{equation}
for every compatible pair of operations.
\end{proposition}
\begin{proof}
Each observation is constant within a group and some observation separates
any two groups. If $c$ could distinguish $a(s)$ from $a(u)$, then
$c\circ a$ would already distinguish $s$ from $u$. Thus $\bar a([s])=[a(s)]$
is well defined and determines $\bar a$ uniquely. Apply this rule twice
to get the composition formula.
\end{proof}

\paragraph{A new use.}
Suppose $\mathcal C_i\subseteq\mathcal D_i$ at each stage.
Agreement under $\mathcal D_i$ implies agreement under $\mathcal C_i$,
so adding continuations can only split groups or leave them intact.
If both families satisfy the closure assumption above, projecting each
new group to its old group commutes with every old operation. Both routes
take the new group of $s$ to the old group of $a(s)$. This correspondence
extends to whole programs \citep{maclane1998categories}.

\begin{proposition}[Composition]\label{prop:composition}
For stages $a_i,a'_i$ of two programs, suppose the maps $t_i$ between
their states satisfy
\begin{equation}
   a'_i\circ t_i=t_{i+1}\circ a_i,\qquad 0\le i<m.
   \label{eq:square}
\end{equation}
Then $A'\circ t_0=t_m\circ A$ for the full programs
$A=a_{m-1}\circ\cdots\circ a_0$ and $A'=a'_{m-1}\circ\cdots\circ a'_0$.
\end{proposition}
\begin{proof}
Apply~\eqref{eq:square} successively to $A'\circ t_0$, starting with $a'_0\circ t_0$.
\end{proof}

If two states look alike but give different readings $c$ after action
$a$, the prediction $c\circ a$ separates them now. This is the idea
behind predictive representations of state \citep{littman2001predictive}.
Updating that prediction after $b$ may require another, $c\circ a\circ b$.

\subsection{Learning the response to the next example}

Consider a scalar fit minimizing
$\tfrac12\sum_i(w-y_i)^2+\tfrac12 w^2$. With $n$ examples let
$H=n+1$, so $w=\sum_i y_i/H$. Both histories $(2)$ and $(2,1,1)$ give
$w=1$, hence the same score $xw$ on every query $x$. Appending $-3$
changes the two fits to $-1/3$ and $1/5$. Even the signs now disagree.

Appending a target $z$ changes the fit by a fraction $\kappa$ of its
prediction error. The fraction itself has a simple update,
\[
  w^+=w+\kappa(z-w),\qquad
  \kappa=\frac{1}{H+1},\qquad
  \kappa^+=\frac{\kappa}{1+\kappa}.
\]
Suppose the learner observes $w$ before an update and $w^+$ afterwards.
Whenever $z\ne w$, it can infer $\kappa=(w^+-w)/(z-w)$ and hence
$\kappa^+$. It can now predict the effect of the next target and continue
updating both numbers. An example with $z=w$ changes the future response
but reveals nothing about it through the change in score.

\clearpage
\section{What to keep for repeated least-squares updates}
\label{sec:updates}

For training rows $x_i^\top$ in $X$, targets $y$ and a fixed penalty
$R\succ0$, consider the loss
\[
  L(w)=\tfrac12\|Xw-y\|^2+\tfrac12 w^\top Rw.
\]
Write $H=X^\top X+R$ for the Hessian and $b=X^\top y$.
The coefficients $w=H^{-1}b$ give the score $x^\top w$ at any $x\in\R^d$.

Suppose every new feature vector has the form $Ua$, where
$U\in\R^{d\times r}$ is known and has full column rank, $1\le r\le d$.
An example $(Ua,z)$ changes the state by
\begin{equation}
 H^+=H+Uaa^\top U^\top,\qquad b^+=b+Uaz .
 \label{eq:append}
\end{equation}
The weights $w$ suffice for prediction. To keep learning, we can
also retain how $H^{-1}$ acts on the columns of $U$. The responses
to possible new examples allow us to recover precisely this information.

\begin{proposition}[A state for repeated updates]\label{prop:updates}
Let $H$ be positive definite and $b$ arbitrary. Allow every finite sequence
of updates~\eqref{eq:append} with $a\in\R^r$ and $z\in\R$, including the
empty sequence. Two initial states yield the same scores on every query
after every such sequence if and only if they agree on
\begin{equation}
  w=H^{-1}b,\qquad K=H^{-1}U.
  \label{eq:summary}
\end{equation}
The scores before and after all possible single updates already determine
this pair.
\end{proposition}

\begin{proof}
Put $G=U^\top K$ and $D=1+a^\top Ga>0$. The rank-one inverse formula gives
$(H^+)^{-1}=H^{-1}-Kaa^\top K^\top/D$, as one can see by multiplying by
$H^+$. Applying this inverse to $b^+$ and to $U$ gives
\begin{equation}
 \begin{aligned}
 w^+&=w+\frac{Ka}{D}(z-a^\top U^\top w),\\
 K^+&=K-\frac{Ka\,a^\top G}{D}.
 \end{aligned}
 \label{eq:update}
\end{equation}
Both formulas use only $(w,K)$, the fixed basis $U$ and the new
example. Equal pairs thus remain equal after each update and yield
identical scores by induction.

Conversely, read the scores at the coordinate vectors to recover $w$.
For column $u_j$ of $U$, consider two alternative updates from the same
initial state, both with input $u_j$. Give one target 1 and the other
target 0. The difference between the resulting coefficient vectors,
again obtainable from scores, is
\[
 d_j=\frac{H^{-1}u_j}{1+u_j^\top H^{-1}u_j}.
 \qquad\text{Hence}\qquad
 H^{-1}u_j=\frac{d_j}{1-u_j^\top d_j}.
\]
The denominator on the right is positive. Repeating this argument for
each $j$ recovers $K$.
\end{proof}

Alongside $w$, the learner can store either the $r$ responses $d_j$
or the matrix $K$ they determine. Both representations give the
coarsest partition in Proposition~\ref{prop:quotient}. The $dr$ entries
of $K$ need not be independent.

\paragraph{Learning along one sequence.}
The proof compares alternative targets from a common state. If the learner
can choose examples and read exact scores at the coordinate vectors before
and after each step, it can recover the \emph{current} state along one run.
At step $j$ use input $u_j$ and target $u_j^\top w_{j-1}+1$. Writing
$H_j,w_j$ for the results, \eqref{eq:update} gives
$v_j=w_j-w_{j-1}=H_j^{-1}u_j$. Each previously recovered column
$k_i=H_{j-1}^{-1}u_i$ becomes $k_i-v_j(u_j^\top k_i)$ by the same
inverse formula. Append $v_j$ to these columns. After $r$ steps the learner
has $(w_r,H_r^{-1}U)$ and can use~\eqref{eq:update} directly.

\clearpage
\section{Keeping an earlier update rule when queries change}
\label{sec:batches}

Suppose an earlier task asks only for scores at $Uc$. It reads
$c^\top p$ with $p=U^\top w$. Multiplying~\eqref{eq:update} by
$U^\top$ gives an update on $(p,G)$, where $G=U^\top K$. Projecting
$(w,K)$ after each update thus recovers the earlier task's state
even if a new task also queries directions outside the subspace.

In particular, write $\pi(w,K)=(U^\top w,U^\top K)$ and let $T$
denote the update of the richer state for one new example. Its projected
update $\bar T$ satisfies $\pi\circ T=\bar T\circ\pi$. The two tasks
therefore agree on their common queries after any sequence of allowed
updates. A common score may change at every step.

\paragraph{A new direction.}
For $U=e_1$ and $w=0$, the matrices $H^{-1}=I_2$ and
$H^{-1}=\diag(1,2)$ both give $K=e_1$. Updates along $e_1$ cannot
distinguish them. After $(e_2,1)$ the scores on $e_2$ are $1/2$ and $2/3$.
Thus even $(w,K)$ may lack information needed for a new
\emph{update} direction.

\subsection{How a batch acts on the earlier state}

Put $P=G^{-1}$ and $m=Pp$. To interpret $P$, fix the projected
coefficients at $s$ and complete the square in the remaining variables,
\[
 \min_{U^\top \tilde w=s} L(\tilde w)
 =L(w)+\tfrac12(s-p)^\top P(s-p)
 =\tfrac12 s^\top P s-m^\top s+\text{constant}.
\]
Indeed, $w+KP(s-p)$ satisfies the constraint and its gradient under
$L$ is $UP(s-p)$, orthogonal to every feasible variation. Thus $P$
measures curvature in the coordinates the program uses.

Each new example adds $\tfrac12(a^\top s-z)^2$ to this minimum, since
the new term is constant over the constraint. Collecting terms for a
batch $\mathcal B$ of examples $(Ua_i,z_i)$ gives
\begin{equation}
 (P,m)\longmapsto (P+B,m+v),\qquad
 B=\sum_{i\in\mathcal B}a_i a_i^\top,\quad
 v=\sum_{i\in\mathcal B}a_i z_i .
 \label{eq:batch}
\end{equation}
Batches translate $(P,m)$ and hence commute. An intermediate score
$c^\top P^{-1}m$ can still reveal their order.

When singleton batches are allowed, $(P,m)$ is again minimal in the
sense of Proposition~\ref{prop:quotient}. Scores determine $p$. As in
Proposition~\ref{prop:updates}, changing the target on $Ue_j$ from $0$
to $1$ changes the updated $p$ by $Ge_j/(1+G_{jj})$, revealing column $j$ of $G$.

For example, take $U=e_1$ in two dimensions and $H=I_2$. The fits
$w=(1,2)^\top$ and $w=(1,7)^\top$ give different answers on $e_2$.
Restricting queries to the first axis makes the second coefficient
irrelevant. Both fits start from $P=m=1$ and remain indistinguishable
through every allowed batch. A learner given only the earlier state
cannot recover the answer on $e_2$ from it.

\subsection{Freedom within a batch}

For the matrix $C$ with rows $a_i^\top$ and target vector $y$, the
batch contributes $B=C^\top C$ and $v=C^\top y$. Both are invariant
under row permutations and, for real targets, under any orthogonal
mixing $(C,y)\mapsto(OC,Oy)$.

An orthogonal change $a_i\mapsto Qa_i$ in feature coordinates sends
$(B,v)$ to $(QBQ^\top,Qv)$. Transforming the initial state accordingly yields
\[
 \bigl(Q(P+B)Q^\top,\ Q(m+v)\bigr).
\]
Thus mixing rows preserves the instruction, while rotating the
features preserves the score at the corresponding query $UQc$.

A program that uses only the final batch update can let the learner
choose how to mix the rows. We next study how a learner can use such
freedom to carry out an instruction.

\clearpage
\section{What a planner can leave to a controller}
\label{sec:grasp}

Consider a robot moving a pot from a shelf to a burner. Two grips
bring the pot to the same pose just outside the shelf. With one grip
the arm can lower the pot onto the burner. With the other the gripper
gets in the way. We fix the scene throughout this example, adapted from
\citet[Section~3.3.1]{garrett2021tamp}.

A robot that varies its grip while keeping the destination fixed
could discover this difference by trying to place the pot. It could
then predict which destinations each grip leaves accessible. A related
dependence arises when using a hook to pull a block within reach
\citep{agia2023stap}. How far the hook extends depends on where the
robot grasps it.

\subsection{How a new skill can let the planner ignore a difference}

\citet{li2026resync} study how robots can learn recovery skills and
use them in planning. Suppose our robot learns to set the pot on a
free counter, change grips and finish the transfer.
Let $G_s$ be the grips that bring the pot to the specified pose,
$G_b$ those permitting direct placement from there and $G_c$ those
permitting transfer via the counter. Assume that grip and pose
determine feasibility, including reach and collision constraints.

\begin{center}
\small
\renewcommand{\arraystretch}{1.16}
\begin{tabular*}{\linewidth}{@{\extracolsep{\fill}}ll@{}}
\toprule
Instruction & Grips available to the controller\\
\midrule
Take the pot off the shelf & $G_s$\\
Take it off ready for direct placement & $G_s\cap G_b$\\
Take it off ready for delivery, allowing a regrasp & $G_s\cap(G_b\cup G_c)$\\
\bottomrule
\end{tabular*}
\end{center}

Suppose one grip permits only direct placement and a second requires
a regrasp. The controller must distinguish them to choose a route.
A planner concerned only with delivery can now treat them alike.
Section~\ref{sec:contexts} kept every old continuation fixed. Here
\emph{deliver the pot} changes from failure to success for the second
grip. The old instruction \emph{place directly} still distinguishes
the two grips.

\subsection{Different ways to carry out an instruction}

Let $q,q'$ describe what the program retains before and after an
instruction $a$. At each concrete state $x$, let $\mathcal P_a(x)$ be
the nonempty set of procedures the program leaves to the controller.
Write $F_p(x)$ for the outcome of procedure $p$. If no procedure can
run, use a single failing procedure and let $q'$ distinguish failure.
The instruction has a deterministic effect $A_a$ on these descriptions
precisely when
\begin{equation}
 q'(F_p(x))=A_a(q(x)) \qquad\text{for all allowed }x,\ p\in\mathcal P_a(x).
 \label{eq:choice}
\end{equation}
The controller may choose differently at states with the same $q(x)$.
If instruction $b$ can follow $a$, applying~\eqref{eq:choice} twice
gives $A_b(A_a(q(x)))$ for every permitted pair of choices.
Write $b\star a$ for the combined instruction when available.
A planner choosing $b$ from the outcome of $a$ can make the same
choice after any implementation with that outcome.

Suppose the cook will name one of two burners only after pickup.
The controller must then secure a grip that leaves \emph{both}
deliveries possible, or report failure. If the counter is needed for
another purpose, the cook can ask the robot to leave it free.
The set of feasible grips can shrink again.

\paragraph{Moving the goal.}
Rotate the kitchen about the robot by $g$. Suppose turning a
request $a$ with the scene turns its result in the same way, so
$A_{ga}(gz)=gA_a(z)$ for states $z$. Applying this twice gives
$A_{gb}(A_{ga}(gz))=gA_b(A_a(z))$. The final position turns with the
scene, while the distance to the burner stays fixed.

\clearpage
\section{When a whole batch acts on a smaller state}
\label{sec:gap}
By Section~\ref{sec:batches}, the least extra loss for moving $p$
by a unit vector $a$ is $c(a)=a^\top Pa/2$. A planner may want to
reduce the spread in these costs relative to their sum over an
orthonormal basis. The ratio $(\max c-\min c)/\sum_i c(e_i)$ is the
normalized eigenvalue gap
\[
 D(P)=\lambda_{\max}(P)-\lambda_{\min}(P),\qquad
 \rho(P)=D(P)/\operatorname{tr}P .
\]
Scaling or rotating $P$ leaves $\rho$ unchanged. We construct batches
that let a planner request a reduction by a chosen factor while
reading only $\rho$.

\subsection{Two updates that halve the gap}

Each matrix below has trace one. Add $1/2$ to the first diagonal entry,
then $1/2$ to the second, using zero-target examples along the two axes.

\begin{center}
\begin{tabular}{@{}lccc@{}}
\toprule
Initial $P$ & Initial $\rho$ & After the first update & After both updates\\
\midrule
$\diag(3/4,1/4)$ & $1/2$ & $2/3$ & $1/4$\\
$\diag(1/4,3/4)$ & $1/2$ & $0$ & $1/4$\\
$\diag(3/8,5/8)$ & $1/4$ & $1/6$ & $1/8$\\
$\diag(1/8,7/8)$ & $3/4$ & $1/6$ & $3/8$\\
\bottomrule
\end{tabular}
\end{center}

The first two rows start at $\rho=1/2$ and diverge after one update.
The last two meet at $\rho=1/6$ halfway through and then diverge.
Neither update alone defines a rule on $\rho$. Together they add
$I_2/2$, preserving the eigenvalue difference and doubling the trace.
The resulting rule is $\rho\mapsto\rho/2$.

\subsection{How to construct a batch that works at every scale}

We can adapt the preceding construction to any initial trace
$t=\operatorname{tr}P$. For a fixed list of vectors $u_i$, take
zero-target examples $a_i=\sqrt t\,u_i$ throughout the batch. This gives
\[
 F_J(P)=P+tJ,\qquad J=\sum_i u_i u_i^\top .
\]
The learner reads $t$ once. The program requesting the batch sees only $\rho$.

\begin{proposition}[Batches that act on the gap]\label{prop:gap}
For $r\ge2$ and fixed $J\succeq0$, the value of $\rho(F_J(P))$ depends
only on $\rho(P)$ for all positive definite $r\times r$ matrices $P$
if and only if $J=\alpha I_r$ for some $\alpha\ge0$. In that case
\begin{equation}
 \rho(F_J(P))=k\,\rho(P),\qquad k=(1+r\alpha)^{-1}.
 \label{eq:gap}
\end{equation}
\end{proposition}
\begin{proof}
A scalar increment shifts every eigenvalue equally and multiplies the
trace by $1+r\alpha$. Conversely, write
$E=J-(\operatorname{tr}J/r)I_r$. For sufficiently small $0<\eta<1$,
$P_\pm=I_r/r\pm\eta E$ are positive definite with trace one and the
same gap $\eta D(J)$. After the batch, $P_\pm+J$ have the same trace
but gaps $(1\pm\eta)D(J)$. Equality forces $D(J)=0$.
\end{proof}

To request a factor $0<k<1$, set $\alpha=(k^{-1}-1)/r$. Write $V$ for
the matrix with columns $u_i$. Since $VV^\top=\alpha I_r$ has rank $r$,
at least $r$ examples are needed. With exactly $r$, the solutions
$V/\sqrt\alpha$ are precisely the orthogonal matrices. In the plane
we can choose any first direction and take the second perpendicular to it.

The batch instruction stays fixed under any orthogonal change $Q$ of directions,
\[
 F_{\alpha I_r}(QPQ^\top)=QF_{\alpha I_r}(P)Q^\top .
\]
The lower level may choose a fresh basis each time. Halving the gap and
then shrinking it to a third of its new value leaves one sixth of the
original gap, whatever the two bases.

\subsection{Composing batches at different scales}

The contributions of two fixed batches add in~\eqref{eq:batch}. If
the second batch chooses its length relative to the updated trace,
substitution gives
\[
 F_N\circ F_J=F_{J\,+\,(1+\operatorname{tr}J)N}.
\]
With $J=e_1e_1^\top$ and $N=e_2e_2^\top$ we obtain $J+2N$ in one order
and $2J+N$ in the other. When both are scalar multiples of the identity,
the orders agree and the factors in~\eqref{eq:gap} multiply.

\subsection{Halving the gap in one adaptive update}

Proposition~\ref{prop:gap} fixes the relative increment $J$ in advance.
A learner with access to the full matrix $P$ can instead tailor the
update to the direction of weakest curvature. The planner still reads
only $\rho(P)$ after each instruction.

In two dimensions let $t=\operatorname{tr}P$ and $\Delta=D(P)>0$.
Choose a unit eigenvector $e$ of the smaller eigenvalue. A single
zero-target example with subspace coordinates $\sqrt\mu\,e$ gives
\[
 P'=P+\mu ee^\top,\qquad
 \mu=\frac{t\Delta}{2t+\Delta},\qquad
 \rho(P')=\frac{\Delta-\mu}{t+\mu}=\frac{\rho(P)}2 .
\]
Indeed, $0<\mu<\Delta$, so the smaller eigenvalue increases by $\mu$ and
remains the smaller one. When $\Delta=0$, leave $P$ alone. Rotating $P$
rotates the selected line. The sign chosen for $e$ has no effect.

Starting from $P=\diag(3,1)$, the perpendicular pair produces
$\diag(5,3)$ and the adaptive update produces $\diag(3,1.8)$.
In each case the gap falls from $1/2$ to $1/4$. Both procedures satisfy
\eqref{eq:choice} with $q=q'=\rho$ and $A_a(z)=z/2$. The planner can use
either and then request another halving. If it could also read the trace,
it could tell them apart.

\subsection{When the instruction specifies a distribution}
\label{sec:law}

The planner can also specify how the learner samples a direction.
Even when the effect of each fixed direction depends on information
hidden from the planner, the current gap may determine the entire
distribution of the next one.

Write $X'$ for the result of a randomized instruction $a$ from concrete
state $x$. Include any memory carried between calls in the state.
For every event $E$ in the next description, require a transition
probability $K_a$ such that
\begin{equation}
 \Pr\{q'(X')\in E\mid x,a\}=K_a(q(x),E)
 \quad\text{for every }x .
 \label{eq:law}
\end{equation}
This is the counterpart of lumpability for finite Markov chains
\citep[Theorem 6.3.2]{kemeny1976finite}. For two successive instructions
satisfying~\eqref{eq:law}, conditioning on the intermediate state gives
\[
 K_{b\star a}(z,E)=\int K_b(z',E)\,K_a(z,dz').
\]
If the planner chooses $b$ after seeing $z'$, use $b(z')$ inside
the integral. In Proposition~\ref{prop:quotient} a continuation fixes
the random choices. Here the learner makes a private draw according
to the specified rule.

In the kitchen, two pickup procedures might have the same chance of
lifting the pot. If one tends to produce grips outside $G_b$, their
chances of completing a direct transfer can differ. A planner that
wants to predict the transfer needs the probability of ending the
pickup ready to place the pot on the burner.

\clearpage
\subsection{A random direction in the plane}

For a fixed size $\lambda>0$, let the learner draw a line independently
of $P$ and let $v$ be a unit vector on that line. Use the same scaling
by the initial trace $t$ as before. The update is
$P'=P+t\lambda vv^\top$. By Proposition~\ref{prop:gap} no fixed line
induces an operation on the gap for all $P$.

\begin{proposition}[An operation in distribution]\label{prop:random}
In dimension two, the law of $\rho(P')$ depends only on $\rho(P)$ for
every positive definite $P$ if and only if the sampled line is uniform
in angle modulo $\pi$. In that case, writing $\rho=\rho(P)$,
\begin{equation}
 \mathbb E[\rho(P')^2\mid P]=\frac{\rho^2+\lambda^2}{(1+\lambda)^2}.
 \label{eq:moment}
\end{equation}
\end{proposition}
\begin{proof}
In an eigenbasis starting with a largest eigenvector, let $\phi$ be
the angle of the sampled line. The diagonal difference and twice the
off-diagonal entry of $P'/t$ are $\rho+\lambda\cos 2\phi$ and
$\lambda\sin 2\phi$. Their squared sum is the squared eigenvalue
difference of $P'/t$. Dividing by its squared trace gives
\[
 \rho(P')^2=
 \frac{\rho^2+\lambda^2+2\lambda\rho\cos 2\phi}{(1+\lambda)^2}.
\]
A uniform line makes the distribution independent of the eigenbasis.
Averaging the cosine gives~\eqref{eq:moment}.

Conversely, fix $0<\rho<1$ and rotate the starting matrix. For
$0<\delta<\pi/2$, the line lies within angle $\delta$ of the leading
eigenline exactly when $\cos 2\phi\ge\cos 2\delta$. This is a threshold
event for the new gap. Its probability must therefore stay fixed as
the leading eigenline turns. Every arc of a given length has the same
probability, which characterizes the uniform law.
\end{proof}

\paragraph{Choosing a size.}
For a positive gap, differentiating~\eqref{eq:moment} gives
$2(\lambda-\rho^2)/(1+\lambda)^3$. Use $\lambda=\rho^2$ and skip the
update at zero. With a fresh uniform line each time, the planner can
repeat this instruction using only the gap. The learner needs the
trace to set the length but neither eigenvector. For a fixed initial
gap $\rho_0$ the resulting gaps satisfy
\[
 \mathbb E[\rho_n^2]\le\frac{\rho_0^2}{1+n\rho_0^2}.
\]
Indeed $f(x)=x/(1+x)$ is increasing and concave, so
$\mathbb E[\rho_{n+1}^2]=\mathbb E[f(\rho_n^2)]\le f(\mathbb E[\rho_n^2])$.
The bound follows by iteration. An individual draw can increase the gap.

\paragraph{What the next instruction can tell apart.}
Draw one of the two coordinate axes with equal probabilities and take
$\lambda=\rho=1/2$. For a diagonal $P$ the new gap is $0$ or $2/3$.
Rotate $P$ by $45$ degrees and the new gap is always $\sqrt{2}/3$.
Both mean squares are $2/9$. A program that stops at zero has a chance
to stop immediately only in the first case.

\paragraph{Two draws with the same individual distributions.}
Return to the two examples of length $\sqrt{t/2}$, using the trace
at the start of the pair. Choose the first line uniformly and the
second perpendicular to it. Each line is uniform, and the gap halves
on every run. Drawing the second line independently keeps both
individual distributions. Yet even from $P=tI_2/2$ the final gap is
now $|v^\top w|/2$ for unit directions $v,w$, since $vv^\top+ww^\top$
has eigenvalues $1\pm|v^\top w|$. The gap is positive almost surely.
The second draw must depend on the direction actually chosen in the first.

\clearpage
\section{How a new use makes a change of units observable}
\label{sec:coordinates}

In Section~\ref{sec:gap}, rotating the matrix leaves the planner's
goal unchanged and rotates the direction of the controller's adaptive
update. A learner can likewise adjust how it uses neural features
when their coordinates change. The adjustment depends on the use.

Suppose a learner reuses the features of a linear classifier $Wh+b$
to assign queries to their nearest class mean. An invertible change
$h'=gh$ preserves the original scores if we replace $W$ by $Wg^{-1}$.
Transforming the query and the means by $g$ can still change which
mean is nearest.

\begin{figure}[ht]
  \centering
  \includegraphics[width=.80\linewidth]{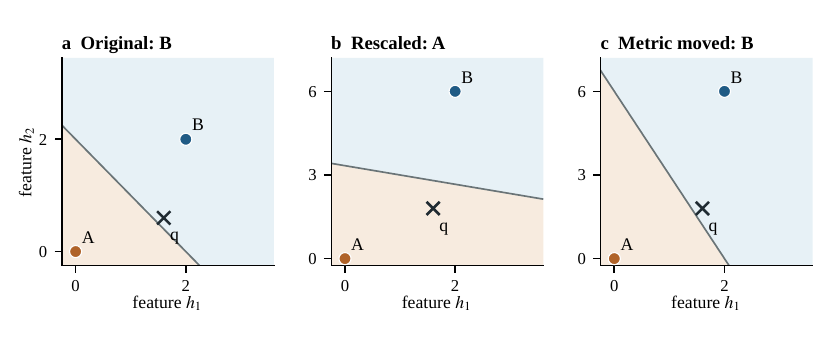}
  \caption{A change of units moves the class centers and the query together.
  Tripling the second coordinate changes the nearer center from B to A.
  Giving the squared difference on that coordinate weight $1/9$ restores
  the original distances and the choice of B.}
  \label{fig:centers}
\end{figure}

In Figure~\ref{fig:centers}, the squared distances change from $2.92$
and $2.12$ to $5.80$ and $17.80$. With $\mu'=g\mu$, requiring a squared
distance, a score and a penalty to stay unchanged for all arguments
determines how their coefficients transform. Here $M,R$ are symmetric and
$g^{-\top}=(g^{-1})^\top$.
\begin{equation}
 \begin{aligned}
 \text{Squared distance}\quad &(h-\mu)^\top M(h-\mu) &\quad M'&=g^{-\top}Mg^{-1},\\
 \text{Linear score}\quad &h^\top w                & w'&=g^{-\top}w,\\
 \text{Penalty}\quad &w^\top Rw                     & R'&=gRg^\top .
 \end{aligned}
 \label{eq:coordinates}
\end{equation}
Reading only the nearer center leaves one degree of freedom. Fix
positive definite $M,M'$ and a common priority on ties. The labels
agree for all queries and all pairs of centers exactly when
$g^\top M'g=cM$ for some $c>0$. Indeed, for centers $\pm v$ the two
rules read the signs of $h^\top Mv$ and $h^\top g^\top M'gv$. Equality of the
decision halfspaces makes $M^{-1}g^\top M'g$ send every nonzero $v$
to a positive multiple of itself. Applying the map to basis vectors
and their pairwise sums forces a common multiplier. Conversely, a
common positive factor preserves every comparison. This necessity
argument holds the metrics fixed as the centers vary.

\subsection{How a change passes through a sequence}

Let $t_i$ transform the input to stage $i$ in Proposition~\ref{prop:composition}.
A stage satisfying~\eqref{eq:square} is \emph{equivariant}. If the final
transformation $t_m$ is the identity, the output is \emph{invariant}.
Coordinate changes act on the groups in Proposition~\ref{prop:quotient} whenever
each new continuation $c'$ gives an allowed old continuation
$c'\circ t_i$. Indeed, $[s]\mapsto[t_i(s)]$ is then well defined and
\eqref{eq:square} passes to the groups.

\paragraph{Equivariance of the update.}

Under $x'=gx$ with $R'=gRg^\top$ as in~\eqref{eq:coordinates},
\[
 H'=gHg^\top,\qquad b'=gb,\qquad U'=gU,
 \qquad (w',K')=(g^{-\top}w,g^{-\top}K).
\]
The invariants $U^\top K$, $U^\top w$ and $x^\top w$ fix the denominator
and prediction error in~\eqref{eq:update}. The direction $Ka$ transforms
by $g^{-\top}$, so the update is equivariant and the next score invariant.

\clearpage
\subsection{How one example makes scale observable}
\label{sec:labels}

Return to the original fit and let the program read only the binary label $\ind[x^\top H^{-1}b>0]$.
Multiplying $H$ by a positive factor divides every score by that factor
and leaves every label alone. The next example adds the same curvature
to both fits, so its weight relative to the old data can differ.

Fix a design $X$ of full column rank and let the program supply any real
target vector $y$ and any query $x$. It keeps $b=X^\top y$. We study
how much the labels tell us about $H$.

\begin{figure}[ht]
 \centering
 \includegraphics[width=.91\linewidth]{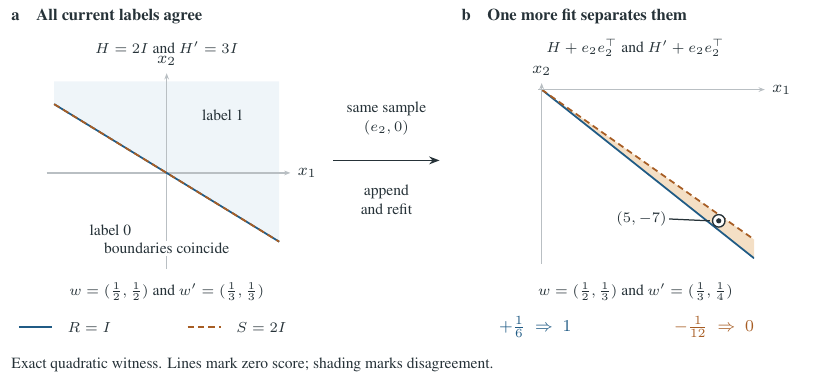}
 \caption{The same new example rotates two coincident decision boundaries
 by different amounts. With $X=I_2$, $y=(1,1)^\top$ and penalties $I_2$
 and $2I_2$, the fits start at $(1/2,1/2)$ and $(1/3,1/3)$. Appending
 $(e_2,0)$ yields $(1/2,1/3)$ and $(1/3,1/4)$. The query $(5,-7)$
 now scores $1/6$ and $-1/12$.}
 \label{fig:witness}
\end{figure}

\begin{proposition}[Current labels and one more example]\label{prop:ray}
Let $d\ge 2$ and fix a nonzero vector $v$. For two fixed positive definite
penalties, the labels agree for every $y,x$ exactly when the corresponding
Hessians satisfy $H'=cH$ for some $c>0$. Requiring this agreement both
before and after appending $(v,0)$ is equivalent to $H'=H$.
\end{proposition}
\begin{proof}
Full column rank lets $b=X^\top y$ range over all vectors. For each nonzero
$b$, equality of the positive halfspaces in $x$ makes $H'^{-1}b$ a positive
multiple of $H^{-1}b$. The linear map $H'^{-1}H$ therefore sends each
nonzero vector to a positive multiple of itself. Applying it to $e_i,e_j$
and $e_i+e_j$ shows that the multipliers on all basis vectors agree.
Thus $H'=cH$, and the converse follows by rescaling the score.

Adding $(v,0)$ leaves $b$ unchanged. Applying the same argument again gives
$H'+vv^\top=k(H+vv^\top)$ for some $k>0$. Hence
$(c-k)H+(1-k)vv^\top=0$. The matrices have ranks $d$ and one, so neither
is a multiple of the other. Therefore $k=c=1$. Equal Hessians
give equal labels in both cases.
\end{proof}

In Figure~\ref{fig:witness}, rescaling features by
$g=I_2/\sqrt2$ and keeping a numerical penalty of $I_2$ produces exactly
the second fit when expressed in the original coordinates. More generally,
a penalty $R'$ used on transformed features pulls back to
$g^{-1}R'g^{-\top}$. With corresponding new rows $v$ and $gv$,
Proposition~\ref{prop:ray} forces $R'=gRg^\top$ for agreement in both
settings.

The freedom to vary targets matters. With a single $b=e_1$, $v=e_2$ and
Hessians $2I_2,3I_2$, all labels agree both times. In one dimension every
positive Hessian gives the same zero-threshold labels.

\clearpage
\section{Refitting classifiers on neural features}
\label{sec:refit}

In Figure~\ref{fig:centers} we adjusted the distance by hand. A classifier
can make this adjustment itself by estimating how much each feature
varies within a class. Tripling one coordinate multiplies its sample
variance by nine. For a diagonal distance rule, weighting by the
reciprocal variance supplies precisely the missing factor of $1/9$.
The classifier can estimate this weight in the new units.

Let $\Sigma$ be the pooled within-class covariance of the training features
and $\diag\Sigma$ its diagonal part. Assume each class is represented and
each diagonal entry is positive. For $0<\lambda\le 1$ set
\[
 C_\lambda=(1-\lambda)\Sigma+\lambda\diag\Sigma .
\]
This corresponds to standardizing each coordinate by its within-class
standard deviation, shrinking the resulting covariance toward the identity,
then undoing the standardization. The classifier uses
$M=C_\lambda^{-1}$ to measure distance to the class means.

Apply one positive diagonal $g$ to every training, selection and query
vector. Refitting gives
$\Sigma'=g\Sigma g^\top$ and $\diag\Sigma'=g(\diag\Sigma)g^\top$.
The refitted $C'_\lambda$ therefore equals $g C_\lambda g^\top$.
Its inverse gives exactly the distance matrix in~\eqref{eq:coordinates}.
A least-squares classifier can
similarly use $R=\diag S$, where $S$ is the total centered feature
covariance with positive diagonal. Both covariance estimates use the number
of training examples as their divisor. Each candidate then gives the same
class scores in both coordinate systems. A fixed tie rule yields the same
validation counts, the same choice of $\lambda$ and the same predictions.
An \emph{isotropic} rule replaces all the diagonal entries by their
mean. This generally loses the ability to adjust to a change in the
units of a single feature.

\paragraph{A controlled comparison.}
We report two experiments from our longer study of representation
reuse. Three OpenOOD ResNet-18 checkpoints \citep{zhang2024openood15} and one
ViT-base classifier supplied the features for CIFAR-100
\citep{krizhevsky2009cifar}. We fit each classifier on 50,000 training
images, selected its parameters on 1,000 test images and evaluated it
on the remaining 9,000. The first of two rescalings used the SmoothQuant
formula \citep{xiao2023smoothquant} without quantization. For feature and
head-column absolute maxima $a_j$ and $m_j$ over the selection images
and classes respectively, the scale was
$g_{jj}=1/\max\{\sqrt{a_j/\max(m_j,10^{-5})},10^{-5}\}$.
The ratio of largest to smallest scale ranged from 1.56 to 1.84.
The second multiplied half the coordinates by $\sqrt2$ and the other
half by $1/\sqrt2$ using a fixed split (seed 20260920).

For each rescaling, we replaced $W$ by $Wg^{-1}$ in the original
classifier and refit the others independently. For centroid rules we chose
$\lambda$ from $(0.01,0.1,0.5,1)$ when using shrinkage. The linear probes
fit one-hot labels with an unpenalized intercept, mean squared loss and
penalty $\lambda w^\top Rw$ per class, with
$\lambda\in(10^{-4},10^{-3},10^{-2},10^{-1},1)$ in that order.
Ties in validation accuracy favored the first candidate in the list.
Ties in class scores favored the lowest class index.

\begin{table}[ht]
 \centering
 \caption{Median percentage of changed class predictions over four models.
 The last column gives the range of accuracy changes in percentage points
 across all eight model and rescaling pairs for each classifier.}
 \label{tab:predictions}
 \small
 \begin{tabular}{@{}lrrr@{}}
 \toprule
 Classifier & Formula & Fixed split & Accuracy change \\
 \midrule
 Euclidean centroid & 1.57 & 4.21 & $-0.47$ to $+0.10$ \\
 Centroid, isotropic shrinkage & 0.47 & 2.38 & $-0.53$ to $+0.40$ \\
 Centroid, diagonal shrinkage & 0.00 & 0.00 & $0.00$ \\
 Linear probe, isotropic penalty & 0.09 & 0.06 & $-0.08$ to $+0.02$ \\
 Linear probe, diagonal penalty & 0.00 & 0.00 & $0.00$ \\
 \bottomrule
 \end{tabular}
\end{table}

Under the fixed split, the Euclidean classifier changed a median of
$4.21\%$ of its predictions. Its accuracy changed by at most $0.47$
percentage points on any model (Table~\ref{tab:predictions}). Gains on some
images offset losses on others. Neither diagonal rule changed a single
prediction in the eight comparisons. The isotropic probe also kept every
prediction for two of the ResNets.

\clearpage
\subsection{Reusing the order of scores}

A learner can also use the features to decide whether to accept an
image as belonging to the training distribution. Suppose several
detectors have scored the images. At the next level the learner
chooses a detector, sets a cutoff and decides which images to accept.
The construction of Section~\ref{sec:contexts} tells us how much of
the score table these operations need.

Each column gives one candidate's scores. On validation images, give
the candidate one point for each positive scored above a negative
and half a point for a tie. The mean over such pairs is the empirical
area under the receiver operating characteristic curve (AUROC).
Choose the first candidate attaining the maximum. Take its $k$th
smallest calibration score as the cutoff and accept a query if its
score strictly exceeds the cutoff.

\begin{proposition}[What the acceptance decisions determine]\label{prop:order}
Consider two finite tables on the same set of at least four images
and the same nonempty set of candidates.
Allow every nonempty ordered subset of candidates, every choice of
disjoint nonempty positive, negative and calibration sets and a separate
query row, and every valid $k$. Keep the scores fixed as the roles vary.
The tables give the same decisions throughout exactly when each
corresponding column has the same order, including ties.
\end{proposition}
\begin{proof}
The orders determine every validation comparison, hence the selected
candidate, and the comparison of the query with the $k$th calibration
score. Conversely, take one candidate, use one row for calibration and
another as the query, and assign two other rows to validation. The
decision reads out a strict comparison. Exchanging query and calibration
also detects a tie. This recovers every pairwise comparison in each column.
\end{proof}

Thus the learner can replace each score by the number of distinct
scores below it in the same column. These ranks give the coarsest
state for the allowed decisions. With fixed roles some comparisons
may never be used. The ranks still suffice, even if validation positives
double as calibration rows.

The choice of an observed cutoff matters.
With calibration scores $1,3$, a query scoring $2.1$ exceeds their
midpoint. Cubing all scores preserves their order but puts the query
below the new midpoint of $14$.

\paragraph{How changing units reverses a comparison.}
ASH-B \citep{djurisic2023ash} ranks coordinates \emph{within} an image
before the detector ranks images. Its map $S_m$ keeps the $m$ largest
coordinates of $h$, replaces each by $(\sum_j h_j)/m$ and zeros the rest.
At a boundary tie we divide the remaining mask weight equally among the
tied coordinates. The detector scores the image by the log-sum-exp of
the logits $W S_m(h)+b$.

Take $m=1$, $b=0$ and rows $(1,1),(0,0)$ for $W$. A calibration image
$(6/5,1)$ and a query $(9/5,7/10)$ give first logits $11/5$ and $5/2$.
With $g=\diag(1,3)$ and head $Wg^{-1}$, the second coordinate now wins
on both images, giving $7/5$ and $13/10$. The second logit stays zero,
so confidence increases strictly with the first. The query falls below
the recalibrated cutoff even though the original classifier's logits
are unchanged.

\paragraph{Compensating before ranking.}
Fit a diagonal matrix $D$ with $D_{jj}=(\mathbb E_{\rm train}h_j^2)^{1/2}>0$.
Apply ASH-B in these units and restore the scales before classification,
using $D S_m(D^{-1}h)$. Refitting under positive diagonal $g$ gives
$D'=gD$. The ranking now sees the same vector, and the head $Wg^{-1}$
cancels the remaining $g$. Every candidate keeps its scores, so selection
and calibration give the same decisions.

If the learner knows $g$ and retains the original rule, it can instead
apply $g S_m(g^{-1}h')$ to the new features $h'$. This recovers the
original detector's scores exactly. Fitting $D$ needs no record of the
old units, but it changes which coordinates compete for selection.

\clearpage
\paragraph{Preserving decisions and measuring detection quality.}
We compared ASH-B and its root-mean-square (RMS) variant under the
formula rescaling used in Table~\ref{tab:predictions}. For each model
and choice of units we estimated RMS scales on the 50,000 training
images. For each detector we chose the first pruning percentile in
$(65,70,75,80,85,90,95)$ maximizing AUROC on 1,000 held-out CIFAR-100
positives and 972 Tiny ImageNet negatives. We set the cutoff at the
observed fifth percentile on those same positives.

We evaluated each model on 5,000 separate images from each of six
outside datasets (CIFAR-10, Tiny ImageNet, MNIST, SVHN, Textures and
Places365). Across the 24 model and dataset pairs, the median fraction
of changed ASH-B decisions was $6.42\%$. No changed decision involved
a tie at the pruning boundary.
The RMS variant kept every decision under rescaling. In the original
units, however, its AUROC on ViT/MNIST was $0.13282$ below that of
ASH-B, exceeding the prespecified loss limit of $0.10$. Preserving a
rule across units gives no guarantee that it performs as well as the
rule it replaces. The comparisons hold models and images fixed and
give no estimate of the frequency of such changes in deployment.

\section{How reuse can support the formation of further levels}

With the ranks in Proposition~\ref{prop:order}, a learner can try
different calibration sets and cutoffs on the same images without
running a detector again. This freedom comes from knowing which
comparisons the next operation will use. It also guides the choice
of what to change in the computations below.

For example, model stitching fits an adapter between parts of two
networks \citep{bansal2021stitching}. Even with a known change of
coordinates, reuse depends on the downstream rule
\citep{kornblith2019similarity}. Equivariance describes how the
intermediate quantities transform \citep{cohen2019gauge}. In our
example, adjusting the final weights preserves the classifier's
scores. Preserving the detector's comparisons can require an
adjustment before pruning.

\paragraph{When a new task needs more information.}
The update in~\eqref{eq:update} uses classical recursive least squares
\citep{boyd2008least_squares}. Related constructions retain the action
of a covariance on a fixed observation subspace \citep{li2014hikf} or
represent a positive definite matrix on selected directions
\citep{lai2024sift}. Proposition~\ref{prop:updates} shows how to recover
the information needed for repeated updates from the responses to
single examples. With updates confined to a fixed subspace, a learner can extend its
queries beyond the subspace while keeping the earlier task's update
rule, provided it retains the richer state of Section~\ref{sec:updates}.
Extending the \emph{updates} can expose a difference even that state
has lost. These two uses of a fit place different demands on memory.

\paragraph{When the planner needs less information.}
In the plane the controller of Section~\ref{sec:gap} can halve a
positive gap with one adaptive update or two perpendicular updates.
In the first case it uses the direction of weakest curvature. In the
second, it can start with any direction and use that
choice to determine the next one. Each procedure leaves the planner
free to choose another reduction from the resulting gap. A planner
that also cares about the trace may have to choose between them.

\paragraph{How new abilities might lead to further learning.}
A robot that can leave the choice of burner open after pickup can
try transferring the pot to different burners from the same grip.
It can also vary the grip while keeping the destination fixed.
The resulting trials could reveal which obstacles interfere with
each route and help it select a grip in a new kitchen. Our constructions
specify the operations to be supported or the effect to be produced.
How a learner discovers such effects, learns to produce them under
changing conditions and uses them to design new experiments remains open.

\paragraph{AI assistance.}
The author used openai codex for research design, literature review,
implementation, mathematical checks, analysis and writing, including the
preparation of this shorter account. The author is responsible for the
claims and manuscript.

\clearpage
\bibliographystyle{plainnat}
\bibliography{references}
\end{document}